\pdfoutput=1
 \documentclass[letterpaper, 10pt, conference]{ieeeconf}
\IEEEoverridecommandlockouts %

\usepackage{graphicx}
\usepackage{amsmath,amssymb,bm}
\usepackage{booktabs,multirow}
\usepackage{algorithm}
\usepackage[noend]{algpseudocode}
\usepackage{xcolor}
\usepackage{url}
\usepackage{cite}
\usepackage{amsmath}
\usepackage{booktabs}
\usepackage{placeins}
\usepackage{multirow}
\usepackage{amsmath}
\usepackage{amssymb}
\usepackage{bm}
\usepackage{array}
\newcolumntype{Y}[1]{>{\centering\arraybackslash}m{#1}}
\newcolumntype{Z}[1]{>{\raggedright\arraybackslash}m{#1}}

\title{\LARGE \bf
CleanGuide: Clean-Action-Aligned Guidance for Deployment-Time Adaptation of Diffusion Policies}

\author{Seunghun Oh$^{1}$, Chong Han$^{2}$, and Chen Tang$^{1,\dagger}$%
\thanks{$^{1}$Department of Civil and Environmental Engineering, University of California, Los Angeles, CA, USA.}%
\thanks{$^{2}$Applied Mathematics and Computational Science, University of Pennsylvania, Philadelphia, PA, USA.}%
\thanks{$^{\dagger}$Corresponding author.}%
}

\begin{document}

\maketitle
\thispagestyle{empty}
\pagestyle{empty}
\begin{abstract} 
Diffusion policies provide expressive priors over multimodal action chunks, but may be misaligned with deployment-time objectives unseen during training. Gradient-free guidance can adapt a frozen policy to these objectives using only forward cost evaluations. However, guidance operates at intermediate denoising steps, whereas the deployment cost is naturally defined on the rollout induced by an executable clean action chunk. Existing methods bridge this gap with reverse-space guidance proxies that may not faithfully reflect the final clean-action cost. We introduce CleanGuide, a training-free deployment-time adaptation method that resolves this mismatch by deriving its denoising target directly in executable clean-action space, where deployment costs are evaluated. We further introduce a schedule-aware local Gaussian proposal to efficiently generate clean-action candidates online. This clean-action formulation and efficient approximation allow CleanGuide to achieve the strongest overall task performance while enhancing trajectory efficiency and maintaining low inference latency. Across Simple2D, NarrowPassage, and U-trap with unseen obstacles, CleanGuide achieves the highest or tied-highest success rates of 99\%, 89\%, and 100\%, respectively. In 7-DoF Panda motion planning, it achieves 79.4\% success, with 31\% lower per-cycle replanning time and a 20\% lower detour ratio than the strongest baseline. On four MuJoCo residual-reward tasks, CleanGuide achieves the best total return among gradient-free baselines.
\end{abstract}

\section{INTRODUCTION}
Diffusion-based policies and planners can represent multimodal distributions over actions and trajectories~\cite{wang2023diffusionql,janner2022diffuser} and generate temporally coherent action chunks for closed-loop replanning~\cite{chi2023diffusionpolicy,zhou2025dmpc}. However, a pretrained policy is not necessarily aligned with objectives introduced only at deployment, such as unseen obstacles, stricter safety margins, or modified task rewards~\cite{wang2025itps,zhou2025dmpc}.
A straightforward approach is to collect new demonstrations or optimize rollouts and then fine-tune or retrain the policy for each deployment objective, but this requires task-specific data and model updates~\cite{ren2024dppo}. We instead seek to adapt a frozen pretrained diffusion policy directly at deployment, using only evaluations of the newly introduced objective while retaining the useful behavioral prior learned from the original task. 

When a dynamics model or simulator is available, a deployment-time objective can be expressed as a \emph{deployment cost} evaluated on the rollout induced by an action chunk. This enables deployment-time adaptation of diffusion policies by guiding the reverse denoising process toward lower-cost action chunks. Gradient-based guidance obtains such updates using deployment-cost gradients~\cite{carvalho2024mpd,du2025dynaguide,edmp2024}. However, it requires differentiating through both the dynamics and deployment cost at each guided denoising step and is therefore inapplicable to non-differentiable objectives. Gradient-free sampling-based guidance instead generates multiple candidates at each guided denoising step~\cite{park2026grace,zhu2026doit}, evaluates their induced rollouts using forward costs, and reweights the candidates accordingly. This procedure requires no differentiation through the deployment-cost computation and allows the candidate evaluations to be batch-parallelized on a GPU.

However, gradient-free guidance faces a structural difficulty. It requires scoring and manipulating candidates at intermediate denoising steps, when they are still noisy, whereas the deployment cost is defined on final clean action chunks that the robot executes. Fully denoising every candidate before evaluating its cost would substantially increase computation at each guided step. This computational overhead is particularly problematic in receding-horizon control, where each online replanning cycle must be completed within a limited inference-time budget. Existing methods therefore rely on proxies for the eventual executable action chunk: they either evaluate costs directly on intermediate reverse-diffusion candidates or estimate clean action chunks from those candidates and translate the resulting cost-weighted information back into reverse-space guidance. When these proxies fail to accurately reflect the deployment cost of the final clean action chunk, the resulting guidance may not steer denoising toward lower-cost actions.

To address this mismatch, we propose \emph{CleanGuide}, a gradient-free method for deployment-time adaptation that aligns cost evaluation and guidance in executable clean-action space. Starting from a prior-regularized deployment-time objective, we show that its exact denoising target is the cost-weighted conditional mean of clean action chunks given the current noisy state. To estimate this target efficiently, we approximate the clean-action conditional with a schedule-aware local Gaussian centered around the denoiser's  prediction. This proposal generates candidates without additional diffusion-network calls, and their deployment costs determine the weighted mean used to guide denoising. Across the evaluated tasks, CleanGuide achieves the strongest overall performance among gradient-free baselines while improving trajectory efficiency and maintaining low inference latency.

Our contributions are as follows:
\begin{itemize}
    \item \textbf{Clean-Action-Aligned Target Formulation.}
    We derive the exact denoising target induced by the prior-regularized objective as the cost-weighted conditional mean of clean action chunks, directly aligning cost evaluation and guidance in executable clean-action space.

    \item \textbf{Schedule-aware local clean-action proposal.}
    We introduce a schedule-aware local Gaussian approximation to the clean-action conditional and show that it achieves higher success rates than alternative candidate-construction and cost-evaluation schemes.

    \item \textbf{Evaluation across deployment objectives.}
    We evaluate unseen-obstacle adaptation in 2D and 7-DoF motion planning and residual-reward adaptation in MuJoCo. Across these settings, CleanGuide achieves the best overall task performance.
\end{itemize}

\section{RELATED WORK}
\label{sec:related_work}
\subsection{Diffusion Policies and Trajectory Planning} 
Diffusion models play two distinct roles in control and planning. Learned diffusion models capture action or trajectory distributions, as in Diffusion Policy~\cite{chi2023diffusionpolicy}, Diffuser~\cite{janner2022diffuser}, Motion Planning Diffusion~\cite{carvalho2024mpd}, and Diffusion Model Predictive Control~\cite{zhou2025dmpc}. In contrast, Model-Based Diffusion~\cite{pan2024mbd}, its shielded extension Safe MPD~\cite{kim2026safempd}, and DIAL-MPC~\cite{xue2025dialmpc} use diffusion-style sampling for trajectory optimization without requiring a pretrained behavioral prior. Our work builds on the former setting, retaining a pretrained action-chunk prior while adapting its sampling to a deployment cost.

\subsection{Adaptation of Pretrained Diffusion Policies}
Given a pretrained diffusion policy, adaptation can either update its parameters through task-specific optimization, as in DPPO~\cite{ren2024dppo}, or steer its frozen sampler at inference time. Inference-time approaches include human interaction, as in ITPS~\cite{wang2025itps}, and task-objective gradients, as in Motion Planning Diffusion~\cite{carvalho2024mpd}, DynaGuide~\cite{du2025dynaguide}, EDMP~\cite{edmp2024}. Because these gradient-based methods require gradients of their guidance signals, they cannot directly handle non-differentiable objectives. Our work instead adapts a frozen policy using only forward evaluations of the deployment cost.

\subsection{Gradient-Free Diffusion Guidance}
Gradient-free guidance avoids backpropagation through the deployment-cost computation by steering sampling using forward evaluations of candidate costs. This principle is closely related to sampling-based control methods such as MPPI~\cite{williams2017mppi} and Residual-MPPI~\cite{wang2024residualmppi}, although these methods operate outside the diffusion setting. Gradient-free guidance has also been developed for diffusion sampling through soft value-based decoding (SVDD)~\cite{li2024svdd} and tree search~\cite{guo2025treeg}, primarily for non-robotic generative tasks where additional denoiser calls per candidate are affordable.

In robot control and planning, Diffusion-ES~\cite{yang2024diffusiones} evaluates fully denoised trajectories within an outer evolutionary loop. More recent methods incorporate forward-cost evaluations directly into the reverse process. GRACE~\cite{park2026grace} samples one-step reverse-state candidates around the nominal reverse mean, treats each candidate as an action-chunk proxy for rollout-cost evaluation, and uses their cost-weighted mean to update the reverse mean. DOIT~\cite{zhu2026doit} instead maps one-step reverse-state candidates to clean-action surrogates for cost evaluation, but uses the resulting weights to form a score correction in the reverse-diffusion space. In both cases, proxy errors may cause the resulting weights to favor reverse-state updates that do not yield low-cost executable actions. In contrast, CleanGuide forms its guidance target directly from cost-weighted executable clean-action candidates.

\section{PROBLEM FORMULATION}
\label{sec:problem_formulation}

In this section, we formulate deployment-time adaptation of a frozen diffusion action policy used in a receding-horizon control loop. We first define its nominal action-chunk distribution, then specify a deployment cost over action-chunk rollouts under the available dynamics model. Finally, we state a prior-regularized objective that defines the ideal adapted distribution by trading off deployment cost against deviation from the nominal policy.
\subsection{Diffusion Action Policy}
At physical control time $t$, let $o_t\in\mathcal O$ denote the current
observation, including sensory observations and task or goal conditioning. A pretrained conditional diffusion policy with fixed
parameters $\theta$ defines a nominal distribution $p_{\theta,0}(\cdot\mid o_t)$ over clean action chunks, where the subscript $0$ denotes fully denoised diffusion time, not physical control time.
A sample is an $H$-step action chunk
\begin{equation}
A_0 :=
\bigl(a_{t\mid t},a_{t+1\mid t},\ldots,a_{t+H-1\mid t}\bigr)
\sim p_{\theta,0}(\cdot\mid o_t),
\label{eq:action_chunk}
\end{equation}
where $A_0\in\mathbb{R}^{Hd_a}$, $d_a$ is the action dimension, and $a_{t+h\mid t}\in\mathbb{R}^{d_a}$ is the action planned for physical time $t+h$ from observation $o_t$. At deployment, the policy is executed in a standard receding-horizon loop: the controller applies the first $H_{\mathrm{exec}}$ actions, receives $o_{t+H_{\mathrm{exec}}}$, and replans~\cite{chi2023diffusionpolicy}. When $H_{\mathrm{exec}}<H$, the unexecuted suffix provides lookahead for deployment-cost evaluation.

\subsection{Deployment Dynamics and Cost}
Let $x_t\in\mathcal{X}$ denote the system state at physical time $t$. We assume access to a forward-rollout model or simulator
$\widehat f:\mathcal{X}\times\mathbb{R}^{d_a}\rightarrow\mathcal{X}$, which predicts the next state from a state--action pair and can be evaluated numerically. Given the current state $x_t$ and a candidate clean action chunk $A_0$, we define the predicted rollout by
\begin{equation}
    \widehat x_{0\mid t}=x_t,\;
\widehat x_{h+1\mid t}
    =\widehat f\bigl(\widehat x_{h\mid t},a_{t+h\mid t}\bigr),
    \ h=0,\ldots,H-1,
    \label{eq:predicted_rollout}
\end{equation}
where $\widehat x_{h\mid t}$ is the state predicted for physical time $t+h$ using the action chunk planned at time $t$. Thus,
$\widehat x_{0:H\mid t}$ denotes the full predicted state sequence associated with $A_0$.

We evaluate this rollout using a deployment cost
\begin{equation}
    J(A_0;o_t)
    :=\mathcal{J}(\widehat x_{0:H\mid t},A_0;o_t),
    \label{eq:deployment_cost}
\end{equation}
where $\mathcal{J}$ is a cost function. Lower $J$ therefore indicates better agreement with the deployment-time objective. %
Since $\mathcal{J}$ assigns finite penalties to constraint
violations, minimizing it favors but does not guarantee constraint satisfaction. The deployment cost may also depend on deployment information absent from $o_t$, such as unseen-obstacle geometry; we suppress this in the notation and
treat $J$ as fixed within each planning call. We require only forward evaluations of $\widehat f$ and $J$; neither is assumed to be differentiable.

\subsection{Prior-Regularized Deployment-Time Adaptation}
The pretrained policy may assign high probability to action chunks whose rollouts incur high deployment cost. Let $\rho(\cdot\mid o_t)$ denote a candidate distribution over clean action chunks at the current observation. Our goal is to
find an adapted distribution $\rho^\star(\cdot\mid o_t)$ that assigns more probability to lower-cost action chunks while preserving the pretrained policy as a behavioral prior:
\begin{equation}
\begin{aligned}
    \rho^\star
    = \arg\min_{\rho}
    \quad &
    \mathbb{E}_{A_0\sim\rho(\cdot\mid o_t)}
    \left[J(A_0;o_t)\right] \\
    &+ \lambda D_{\mathrm{KL}}\!\left(
        \rho(\cdot\mid o_t)
        \,\Vert\,
        p_{\theta,0}(\cdot\mid o_t)
    \right),
\end{aligned}
\label{eq:adaptation_objective}
\end{equation}
where $D_{\mathrm{KL}}(\cdot\Vert\cdot)$ denotes the Kullback--Leibler divergence and $\lambda>0$ controls this tradeoff. Our task is to approximate $\rho^\star$ using the frozen diffusion policy and forward evaluations of the deployment cost within a limited per-replanning computation budget.
\section{METHOD}

\begin{figure*}[t]
    \centering
    \includegraphics[width=0.95\textwidth]{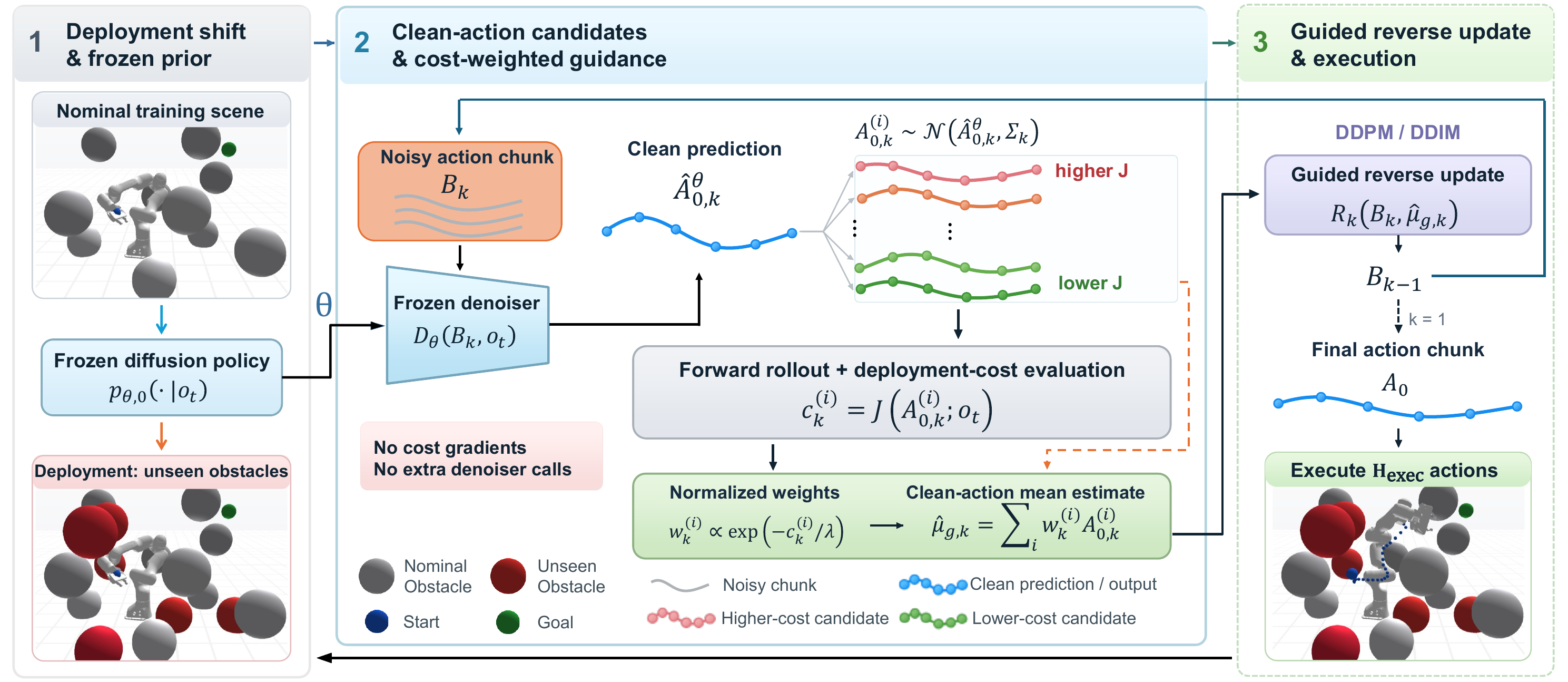}
    \vspace{-2mm}
    \caption{Overview of \textsc{CleanGuide}, our clean-action-aligned method for deployment-time adaptation. (1) A diffusion policy pretrained in a nominal scene remains frozen when unseen deployment constraints arise. (2) At each guided denoising step, the frozen denoiser predicts a clean action chunk, around which schedule-aware local candidates are sampled, rolled out, and scored by the deployment cost. Their normalized weights form a cost-weighted clean-action mean without cost gradients or additional denoiser calls. (3) This mean is used in the DDPM/DDIM reverse update, and the first $H_{\mathrm{exec}}$ actions of the final chunk are executed in a receding-horizon loop.}
    \vspace{-2mm}
    \label{fig:overview}
\end{figure*}
In this section, we present our solution framework, CleanGuide, a gradient-free approach for adapting a pretrained action-chunking diffusion policy toward deployment-time costs. The complete method is summarized in Algorithm~\ref{alg:clean_action_guidance} and illustrated in Figure~\ref{fig:overview}.

\subsection{Exact Clean-Action-Aligned Target}
\label{sec:method_part1}

At each planning call, we seek an action chunk from the adapted distribution in \eqref{eq:adaptation_objective}. For temperature $\lambda>0$, this KL-regularized objective has the solution~\cite{levine2018rlasinference}
\begin{equation}
    p_0^\star(A_0\mid o_t)
    =
    \frac{1}{Z(o_t)}
    p_{\theta,0}(A_0\mid o_t)
    \exp\!\left(
        -\frac{J(A_0;o_t)}{\lambda}
    \right),
    \label{eq:cost_tilted_target}
\end{equation}
where $Z(o_t):=\mathbb{E}_{A_0\sim p_{\theta,0}}
[\exp(-J(A_0;o_t)/\lambda)]\in(0,\infty)$ is the normalizing constant. Here, $p_0^\star=\rho^\star$.

To sample from this target, we adapt the frozen policy's reverse denoising process. Let $B_k$ be the noisy action chunk at step $k$, with $B_0=A_0$ and $K$ reverse steps. Write a reverse step in clean-prediction form as
\[
    B_{k-1}=\mathcal{R}(B_k,\widehat A_{0,k},k),
\]
where $\mathcal{R}$ is the chosen reverse sampler, either DDPM~\cite{ho2020ddpm} or DDIM~\cite{song2021ddim}, and $\widehat A_{0,k}$ is its clean-action prediction. The target score at noise level $k$ determines this prediction through the Gaussian denoising identity. Therefore, the key step is to derive the score induced by $p_0^\star$ and the corresponding clean prediction to insert into $\mathcal{R}$. 

The forward noising kernel defines the noise levels through which the reverse sampler proceeds~\cite{ho2020ddpm}:
\begin{equation}
    q_k(B_k\mid A_0) = \mathcal{N}\!\left(B_k;
    \sqrt{\bar\alpha_k}A_0,(1-\bar\alpha_k)I_{Hd_a}\right),
    \label{eq:forward_process}
\end{equation}
where $\bar\alpha_k$ is the cumulative noise-schedule coefficient, with $\bar\alpha_0=1$ and $0<\bar\alpha_k<1$ for $k\geq1$. Applying this kernel to the adapted clean distribution defines the target marginal $p_k^\star(B_k\mid o_t)=\int q_k(B_k\mid A_0)p_0^\star(A_0\mid o_t)\,\mathrm{d}A_0$. Its score is the quantity needed to guide denoising toward the adapted target. Differentiating $\log p_k^\star$ and substituting \eqref{eq:cost_tilted_target} gives
\begin{equation}
\begin{aligned}
    &\nabla_{B_k}\log p_k^\star(B_k\mid o_t)
    \\&= -\frac{B_k}{1-\bar\alpha_k}
      +\frac{\sqrt{\bar\alpha_k}}{1-\bar\alpha_k}
      \frac{\int A_0\,\omega_k\,\mathrm{d}A_0}
           {\int \omega_k\,\mathrm{d}A_0},
\end{aligned}
    \label{eq:target_score_clean_ratio}
\end{equation}
where $\omega_k := q_k(B_k\mid A_0)\,p_{\theta,0}(A_0\mid o_t)\,
e^{-J(A_0;o_t)/\lambda}$. The ratio in
\eqref{eq:target_score_clean_ratio} is still expressed through the forward kernel, and we now rewrite it as an expectation over clean action chunks. 

Bayes' rule gives $q_k(B_k\mid
A_0)p_{\theta,0}(A_0\mid o_t) = p_{\theta,k}(B_k\mid o_t)\,p_\theta(A_0 \mid B_k,o_t)$, where \(p_{\theta,k}\) denotes the nominal noisy marginal. Substituting this identity into $\omega_k$ introduces the same factor $p_{\theta,k}(B_k\mid o_t)$ in both integrals in \eqref{eq:target_score_clean_ratio}, which cancels from the ratio. Therefore, the ratio equals the cost-tilted conditional mean:
\begin{equation}
    \mu_k^\star :=
    \frac{
        \mathbb{E}_{A_0\sim p_\theta(\cdot\mid B_k,o_t)}
        [A_0\exp(-J(A_0;o_t)/\lambda)]
    }{
        \mathbb{E}_{A_0\sim p_\theta(\cdot\mid B_k,o_t)}
        [\exp(-J(A_0;o_t)/\lambda)]
    },
    \label{eq:cost_tilted_clean_mean}
\end{equation}
which averages clean action chunks compatible with $B_k$, reweighted by their deployment costs, so that \begin{equation}
    \nabla_{B_k}\log p_k^\star(B_k\mid o_t)
    = -\frac{B_k}{1-\bar\alpha_k}
      +\frac{\sqrt{\bar\alpha_k}}{1-\bar\alpha_k}\mu_k^\star.
    \label{eq:target_score}
\end{equation}
By the Gaussian denoising identity (Tweedie's formula~\cite{efron2011tweedie}), the clean prediction corresponding to this score is
\[
    \widehat A_{0,k}^\star
    =\frac{B_k+(1-\bar\alpha_k)\nabla_{B_k}\log p_k^\star}
           {\sqrt{\bar\alpha_k}}
    =\mu_k^\star.
\]
Adapting the reverse sampler then reduces to estimating a cost-weighted mean of clean action chunks compatible with the current noisy state and using it as the clean prediction at each step. Thus, given such clean candidates, forming the guidance target requires only forward evaluations of \(J\), without cost-gradient estimation.

Since $\mu_k^\star$ is a ratio of expectations under
$P_k := p_\theta(\cdot\mid B_k,o_t)$, it admits a self-normalized Monte Carlo estimate. Given $N$ candidates $A_{0,k}^{(i)}\sim P_k$, we evaluate their deployment costs and normalize the tilting factor $e^{-J/\lambda}$ over the sample:
\begin{equation}
\begin{aligned}
    \widehat\mu_{k} &= \sum_{i=1}^{N} w_k^{(i)}A_{0,k}^{(i)}, \
    w_k^{(i)} =
    \frac{\exp(\frac{-J(A_{0,k}^{(i)};o_t)}{\lambda})}
         {\sum_{j=1}^{N}\exp(\frac{-J(A_{0,k}^{(j)};o_t)}{\lambda})} .
\end{aligned}
\label{eq:mc_estimate}
\end{equation}
This cost-weighted average has the same form as an MPPI update~\cite{williams2017mppi}, applied here to estimate the guided clean prediction within diffusion denoising.

We can then insert $\widehat\mu_k$ into the reverse sampler as $B_{k-1}=\mathcal{R}(B_k,\widehat\mu_k,k)$. In our experiments, we adopt the DDIM sampler~\cite{song2021ddim} for efficient online inference. Define the noise prediction associated with a clean prediction $U$ as
\[
    \widehat\epsilon_k(U)
    :=\frac{B_k-\sqrt{\bar\alpha_k}U}{\sqrt{1-\bar\alpha_k}}.
\]
The reverse update is
\begin{equation}
\begin{aligned}
    \mathcal{R}(B_k,U,k)
    &=\sqrt{\bar\alpha_{k-1}}U\\
    &\quad+\sqrt{1-\bar\alpha_{k-1}-\sigma_k^2}\,
       \widehat\epsilon_k(U)+\sigma_k z_k,
\end{aligned}
\label{eq:guided_ddim_update}
\end{equation}
where $z_k\sim\mathcal{N}(0,I_{Hd_a})$ is independently sampled at each step and
\[
    \sigma_k
    :=\eta\sqrt{\frac{1-\bar\alpha_{k-1}}{1-\bar\alpha_k}
        \left(1-\frac{\bar\alpha_k}{\bar\alpha_{k-1}}\right)}.
\]
The parameter $\eta\in[0,1]$ controls sampler stochasticity, and we set $\eta=0.5$ in our experiments. 

\begin{algorithm}[t]
\caption{Clean-Action-Aligned Diffusion Guidance}
\label{alg:clean_action_guidance}
\normalsize
\begin{algorithmic}[1]
    \Statex \textbf{Input:} $o_t$, $D_\theta$, $J$,
    $\{\bar\alpha_k\}_{k=0}^{K}$, $\gamma$, $\lambda$, $N$,
    and reverse sampler $\mathcal{R}$ (DDPM or DDIM)
    \Statex \textbf{Output:} Adapted action chunk $A_0$
    \State $B_K \sim \mathcal{N}(0,I_{Hd_a})$
    \For{$k \gets K$ \textbf{to} $1$}
        \State $\widehat A^\theta_{0,k}
        \gets D_\theta(B_k,o_t,k)$
        \State $\Sigma_k
        \gets \gamma^2(1-\bar\alpha_k)I_{Hd_a}$
        \ForAll{$i\in\{1,\ldots,N\}$ \textbf{in parallel}}
            \State $A_{0,k}^{(i)}
            \sim \mathcal{N}(\widehat A^\theta_{0,k},\Sigma_k)$
            \State $c_k^{(i)}
            \gets J(A_{0,k}^{(i)};o_t)$
        \EndFor
        \State $w_k^{(i)}
        \gets
        \dfrac{\exp(-c_k^{(i)}/\lambda)}
        {\sum_{j=1}^{N}\exp(-c_k^{(j)}/\lambda)}
        \quad \forall\,i$
        \State $\widehat\mu_{g,k}
        \gets \sum_{i=1}^{N}w_k^{(i)}A_{0,k}^{(i)}$
        \State $B_{k-1}
        \gets \mathcal{R}(B_k,\widehat\mu_{g,k},k)$
    \EndFor
    \State \textbf{return} $A_0 \gets B_0$

\end{algorithmic}

\end{algorithm}

\subsection{Schedule-Aware Local Clean-Action Proposal}
\label{sec:method_part2}
The remaining question is how to obtain clean candidates from $P_k := p_\theta(\cdot\mid B_k,o_t)$ at each reverse step. Sampling $P_k$ directly means completing the reverse process from $B_k$ for every candidate, costing up to $N(k-1)$ additional denoiser evaluations at step $k$. We instead construct a local Gaussian surrogate that can be sampled directly around the denoiser's clean prediction in one shot.

To identify the parameters such a surrogate would ideally match, we consider the forward-KL projection of $P_k$ onto the isotropic Gaussian family~\cite{csiszar1975idivergence}. With $d:=Hd_a$, $m_k:=\mathbb{E}_{P_k}[A_0]$, and $C_k:=\operatorname{Cov}_{P_k}[A_0]$,
\begin{equation}
    \operatorname*{arg\,min}_{m,\,s^2>0}
    D_{\mathrm{KL}}\!\left(P_k\,\|\,\mathcal{N}(m,s^2I_d)\right)
    = \left(m_k,\;\frac{\operatorname{tr}(C_k)}{d}\right),
\label{eq:forward_kl_projection}
\end{equation}

Under the MSE denoising objective, the optimal clean-action predictor is the conditional mean~\cite{ho2020ddpm}. We therefore approximate $m_k$ using the frozen pretrained denoiser $D_\theta$:
\begin{equation}
    m_k \approx \widehat A^\theta_{0,k}
    := D_\theta(B_k,o_t,k).
    \label{eq:nominal_clean_prediction}
\end{equation}
This prediction serves as the proposal mean and is already computed by the nominal sampler at each denoising step, requiring no additional denoiser evaluation.

The remaining parameter is the covariance, $\operatorname{tr}(C_k)/d$. To guide the choice of proposal covariance, we consider a Gaussian clean-action prior $\mathcal{N}(\mu(o_t),I_d)$, for which the conditional covariance under the forward process in \eqref{eq:forward_process} is $(1-\bar\alpha_k)I_d$. This dependence motivates broader exploration at high noise and smaller perturbations as denoising progresses. We adopt this schedule for our Gaussian surrogate and introduce $\gamma>0$ to control the overall perturbation magnitude:
\begin{equation}
\begin{aligned}
    g_k(A_0\mid B_k,o_t)
    &= \mathcal{N}\!\left(A_0;\widehat A^\theta_{0,k},\Sigma_k\right), \\
    \Sigma_k &:= \gamma^2(1-\bar\alpha_k)I_{Hd_a}.
\end{aligned}
\label{eq:gaussian_proposal}
\end{equation}
We keep $\gamma$ fixed across denoising steps and select it separately for each task from a coarse set of values using a validation set (see Appendix for details).

At each guided step, we draw $N$ clean-action candidates from $g_k$ in place of $P_k$,
\begin{equation}
    A_{0,k}^{(i)} = \widehat A^\theta_{0,k} + \delta_k^{(i)},
    \qquad \delta_k^{(i)}\sim\mathcal{N}(0,\Sigma_k).
\label{eq:clean_candidates}
\end{equation}
Replacing $P_k$ with $g_k$ in \eqref{eq:cost_tilted_clean_mean} defines the proposal-tilted mean \(\mu_{g,k}\). We evaluate the sampled candidates and use \eqref{eq:mc_estimate} to obtain $\widehat\mu_{g,k}$, which estimates $\mu_{g,k}$. Its accuracy as an approximation to $\mu_k^\star$ depends on how well $g_k$ represents the cost-relevant mass of $P_k$. We then insert $\widehat\mu_{g,k}$ as the clean-action prediction in \eqref{eq:guided_ddim_update}.

Computing this guided clean-action prediction requires no additional denoiser evaluations, since the action candidates are sampled from $g_k$ using the nominal denoiser output. A $K$-step reverse pass therefore retains the nominal $K$ denoiser calls and adds $NK$ deployment-cost evaluations, which can be batched across candidates at each step. To further reduce this overhead, we can apply guidance only during the final $L<K$ denoising steps, using the nominal prediction at earlier steps. This reduces the number of additional cost evaluations from $NK$ to $NL$.

\section{EXPERIMENTS}

In this section, we evaluate CleanGuide against existing gradient-free guidance methods in terms of closed-loop task performance, trajectory efficiency, and inference-time latency under deployment-time objectives absent during training. We consider two adaptation settings. First, we adapt the motion-planning datasets of MPD~\cite{carvalho2024mpd} to receding-horizon action-chunk control, covering 2D point-mass navigation and 7-DoF joint-space planning with unseen obstacles. Second, we evaluate MuJoCo continuous-control tasks~\cite{todorov2012mujoco} under unseen residual-reward objectives. We further compare our schedule-aware local proposal with alternative candidate-construction and cost-evaluation schemes to isolate its contribution.

\subsection{Tasks}

\textbf{Motion planning with unseen obstacles.} 
Following the MPD benchmark~\cite{carvalho2024mpd}, we evaluate deployment-time adaptation to unseen obstacles in three 2D point-mass environments and one 7-DoF Franka Panda environment. For each environment, we train a separate diffusion policy on collision-free demonstrations under the nominal obstacle configuration, allowing it to learn obstacle avoidance implicitly from the demonstrations. At deployment, we introduce previously unseen obstacles to define novel obstacle configurations. In the 2D tasks, the policy observes the point mass's current position and final goal position; in the Panda task, it observes the robot arm's current and goal joint-angle vectors. The denoiser receives no obstacle geometry; unseen-obstacle geometry is used only by the deployment-cost evaluator to score candidate action chunks.

The 2D evaluation comprises \emph{Simple2D}, \emph{NarrowPassage}, and \emph{Empty2D} (U-trap), with 163, 166, and 250 held-out trials, respectively. The 7-DoF \emph{Panda-Spheres3D} task introduces six unseen spherical obstacles and is evaluated over 500 held-out trials. The nominal and deployment-time environments are illustrated in Figs.~\ref{fig:2d_qualitative} and~\ref{fig:panda_snapshots}.

\textbf{Adaptation towards residual rewards.} Beyond obstacle avoidance, deployment may require a pretrained policy to follow new behavioral preferences. Following Residual-MPPI~\cite{wang2024residualmppi}, we encode these preferences as residual rewards introduced only at deployment and evaluate adaptation in four MuJoCo environments: Hopper, HalfCheetah, Ant, and Swimmer. For each environment, we train a diffusion action-chunk policy by behavior cloning a deterministic SAC expert optimized for the base task. We then freeze the policy and guide its sampling using the residual reward to adapt its behavior without retraining. Each environment is evaluated over 200 disjoint held-out episodes.

\subsection{Baselines and Evaluation Protocol}

\textbf{Baselines.}
In our experiments, we compare CleanGuide with four baselines: 1)~\textbf{Prior}, which executes the pretrained policy without deployment-time adaptation; 2)~\textbf{Gradient-Guided Diffusion Policy (GG-DP)}, which is a gradient-based baseline implemented following Motion Planning Diffusion~\cite{carvalho2024mpd}; 3)~\textbf{GRACE}~\cite{park2026grace}, which performs gradient-free guidance through cost-weighted posterior mean estimation; and 4) ~\textbf{DOIT}~\cite{zhu2026doit}, which performs gradient-free guidance using Doob's $h$-transform.

\textbf{Shared Evaluation Protocol.}
Within each task, all methods use the same frozen policy, sampler, and evaluation instances. All gradient-free guidance methods additionally use the same forward-evaluated deployment cost. Method-specific hyperparameters are selected on disjoint validation splits using search grids reported in Table~\ref{tab:hyperparameters}. We evaluate all tasks using receding-horizon action-chunk control, with fixed replanning budgets for motion planning. Detailed hyperparameters, sampler settings, and evaluation budgets are provided in the Appendix.

\textbf{Motion-Planning Protocol.}
The 2D deployment cost penalizes obstacle collisions and insufficient clearance, while the Panda cost additionally accounts for self-collision, workspace-boundary, and joint-limit violations. GG-DP uses the corresponding differentiable surrogate terms.

Task performance is measured primarily by \emph{success}, the percentage of trials that reach the goal without an executed constraint violation or exhaustion of the replanning budget. We further decompose failures into \emph{collision}, indicating insufficient adaptation to the deployment-time constraints, and \emph{unreached}, indicating a loss of the pretrained policy's goal-directed behavior. Trajectory efficiency is measured by the mean number of replanning cycles and the detour ratio relative to the straight-line start--goal distance over successful trials. Inference-time latency is measured by wall-clock time per replanning cycle and per trial. We report standard error of the mean (SEM) for all non-percentage metrics.

\textbf{MuJoCo Protocol.} For MuJoCo, guidance uses the negative accumulated residual reward as the deployment cost, while the base-task reward is retained only for evaluation. We report the base-task, add-on, and total returns, together with wall-clock time per episode, as mean \(\pm\) SEM over held-out episodes.

\subsection{Experimental Results}

\begin{figure}[t]
    \centering
    \includegraphics[width=\columnwidth]{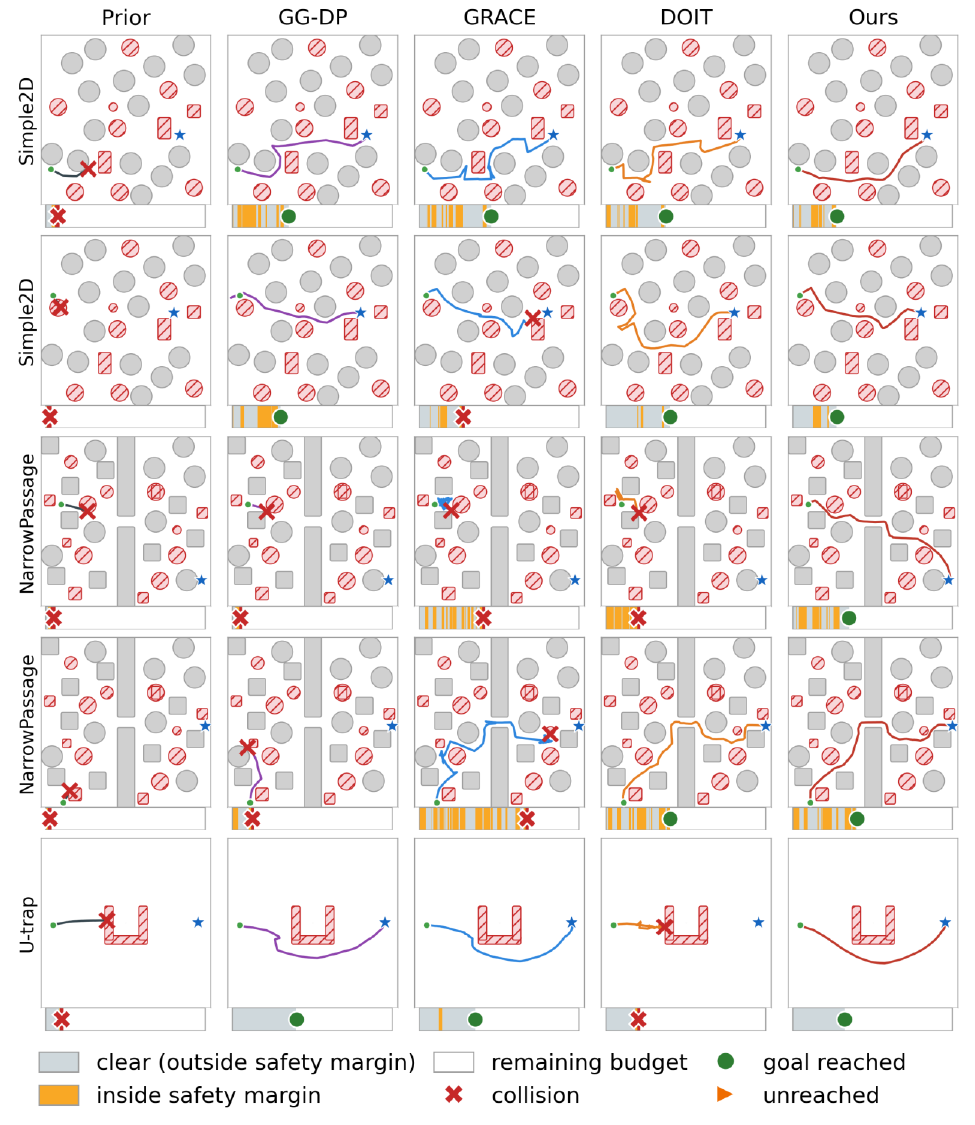}
    \vspace{-4mm}
    \caption{Qualitative closed-loop trajectories under unseen obstacles. Columns compare the unguided prior, GG-DP, GRACE, DOIT, and our method; rows show representative episodes from Simple2D, NarrowPassage, and U-trap. Gray obstacles are present during training, whereas red-hatched obstacles appear only at deployment. Green dots and blue stars mark the start and goal. Bars below the panels summarize safety status over the replanning budget, with orange indicating states inside the safety margin. Red crosses mark collisions, while green circles and orange triangles indicate goal-reached and unreached terminal outcomes.}
    \vspace{-2mm}
    \label{fig:2d_qualitative}
\end{figure}
\begin{table*}[t]
\centering
\setlength{\tabcolsep}{6pt}
\renewcommand{\arraystretch}{1.0}
\caption{2D navigation results under unseen obstacles.}
\label{tab:2d_results}
\vspace{-2mm}
\resizebox{\textwidth}{!}{
\setlength{\tabcolsep}{1.5pt}
\begin{tabular}{@{}l*{18}{c}@{}}
\toprule
& \multicolumn{6}{c}{Simple2D ($n_{\mathrm{eval}}{=}163$)}
& \multicolumn{6}{c}{NarrowPassage ($n_{\mathrm{eval}}{=}166$)}
& \multicolumn{6}{c}{U-trap ($n_{\mathrm{eval}}{=}250$)} \\
\cmidrule(lr){2-7}
\cmidrule(lr){8-13}
\cmidrule(l){14-19}
Method
& \shortstack{Success\\(\%)}
& \shortstack{Collision\\(\%)}
& \shortstack{Unreached\\(\%)}
& \shortstack{Replanning\\cycles}
& \shortstack{Detour\\ratio}
& \shortstack{Time /\\cycle (ms)}
& \shortstack{Success\\(\%)}
& \shortstack{Collision\\(\%)}
& \shortstack{Unreached\\(\%)}
& \shortstack{Replanning\\cycles}
& \shortstack{Detour\\ratio}
& \shortstack{Time /\\cycle (ms)}
& \shortstack{Success\\(\%)}
& \shortstack{Collision\\(\%)}
& \shortstack{Unreached\\(\%)}
& \shortstack{Replanning\\cycles}
& \shortstack{Detour\\ratio}
& \shortstack{Time /\\cycle (ms)} \\
\midrule
Prior
& 21 & 79 & \textbf{0} & 3.3\,$\pm$\,0.2 & 1.06\,$\pm$\,0.03 & 43.2\,$\pm$\,0.2
& 11 & 89 & \textbf{0} & 3.2\,$\pm$\,0.2 & 1.20\,$\pm$\,0.07 & 42.5\,$\pm$\,0.2
& 5 & 95 & \textbf{0} & 4.5\,$\pm$\,0.1 & 1.09\,$\pm$\,0.02 & 42.4\,$\pm$\,0.1 \\
GG-DP
& 95 & 4 & 1 & 10.3\,$\pm$\,0.5 & 1.41\,$\pm$\,0.04 & 193.7\,$\pm$\,0.4
& 84 & 16 & \textbf{0} & 11.3\,$\pm$\,0.5 & 1.62\,$\pm$\,0.05 & 199.7\,$\pm$\,0.6
& 96 & \textbf{0} & 4 & 18.5\,$\pm$\,0.4 & 1.22\,$\pm$\,0.01 & 197.5\,$\pm$\,0.5 \\
GRACE
& 90 & 10 & \textbf{0} & 11.9\,$\pm$\,0.6 & 1.68\,$\pm$\,0.07 & 66.2\,$\pm$\,0.1
& 61 & 25 & 14 & 18.8\,$\pm$\,1.0 & 2.26\,$\pm$\,0.14 & 69.4\,$\pm$\,0.0
& \textbf{100} & \textbf{0} & \textbf{0} & 14.9\,$\pm$\,0.2 & 1.22\,$\pm$\,0.01 & 64.4\,$\pm$\,0.0 \\
DOIT
& 93 & 7 & \textbf{0} & 9.9\,$\pm$\,0.5 & 1.49\,$\pm$\,0.05 & 165.8\,$\pm$\,0.5
& 81 & 17 & 2 & 12.6\,$\pm$\,0.7 & 1.83\,$\pm$\,0.07 & 142.7\,$\pm$\,0.3
& 97 & 2 & 1 & 14.0\,$\pm$\,0.2 & 1.28\,$\pm$\,0.02 & 162.0\,$\pm$\,0.5 \\
\textbf{Ours}
& \textbf{99} & \textbf{1} & \textbf{0} & 9.3\,$\pm$\,0.4 & 1.35\,$\pm$\,0.03 & 70.8\,$\pm$\,0.1
& \textbf{89} & \textbf{8} & 3 & 13.4\,$\pm$\,0.7 & 1.78\,$\pm$\,0.07 & 69.1\,$\pm$\,0.1
& \textbf{100} & \textbf{0} & \textbf{0} & 14.1\,$\pm$\,0.1 & 1.19\,$\pm$\,0.00 & 69.9\,$\pm$\,0.0 \\
\bottomrule
\end{tabular}
}
\vspace{-4mm}
\end{table*}

\textbf{2D Navigation under Unseen Obstacles.} Table~\ref{tab:2d_results} shows that our method achieves the highest success rates in Simple2D and NarrowPassage (99\% and 89\%) and ties for the highest in U-trap (100\%). GG-DP and DOIT provide the closest performance but require $2.1$--$2.9\times$ the per-cycle inference time of our method, reflecting the additional gradient computations for deployment-cost guidance in GG-DP and gradients of reverse-transition log probabilities in DOIT. Among gradient-free methods, our method achieves the lowest detour ratio in every environment, suggesting that constructing and evaluating candidates directly in clean-action space better preserves efficient goal-directed motion while adapting to unseen obstacles. Figure~\ref{fig:2d_qualitative} illustrates the resulting collision-free rerouting behavior.

\begin{figure}[t]
    \centering
    \includegraphics[width=\columnwidth]{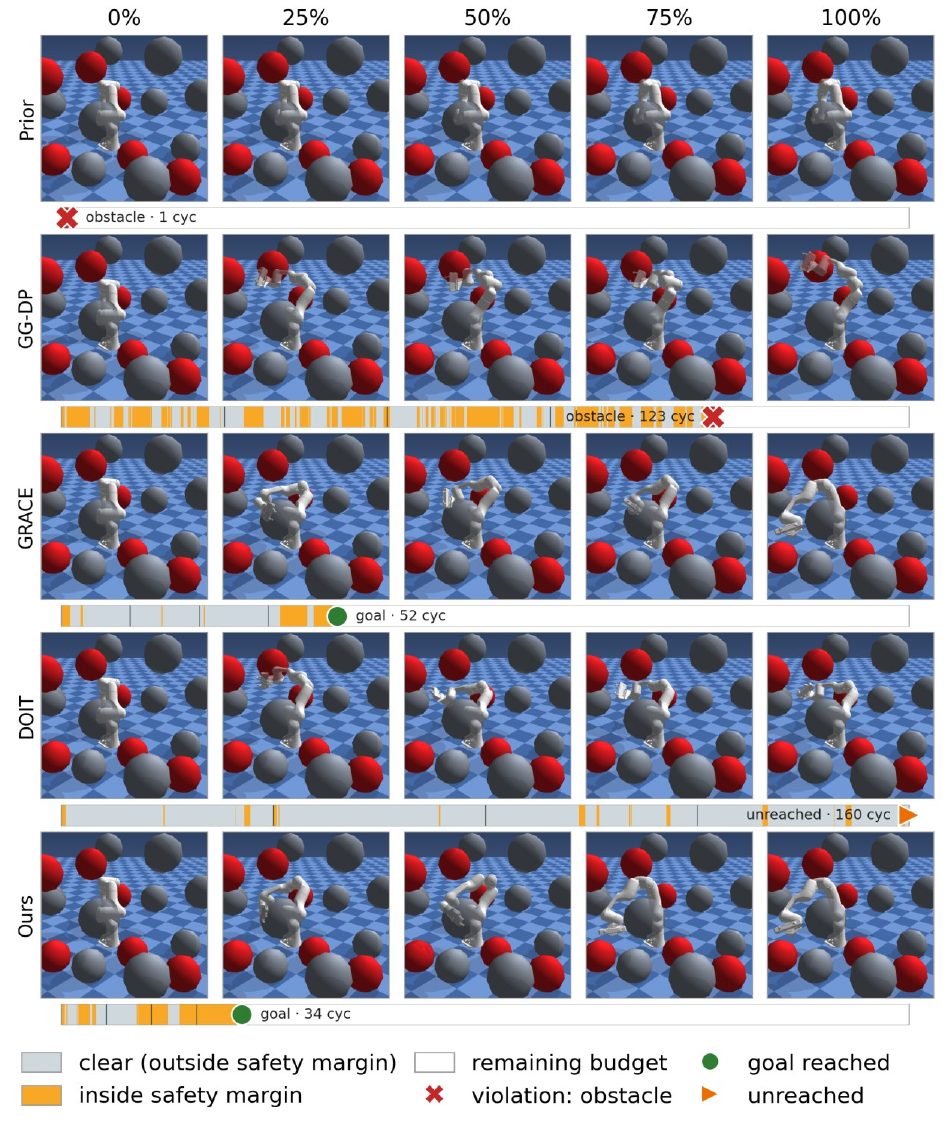}
    \vspace{-4mm}
    \caption{Representative closed-loop rollouts for a shared Panda-Spheres3D start--goal query. Rows compare methods, and columns show snapshots at 0\%, 25\%, 50\%, 75\%, and 100\% of each episode. Red and gray spheres denote deployment-time and nominal obstacles, respectively. Bar colors and terminal markers follow Fig.~\ref{fig:2d_qualitative}.}
    \vspace{-2mm}
    \label{fig:panda_snapshots}
\end{figure}
\begin{table}[t]
\centering
\setlength{\tabcolsep}{6pt}
\renewcommand{\arraystretch}{1.0}
\caption{Panda-Spheres3D results with six unseen obstacles. }
\label{tab:3d_results_best2}
\vspace{-2mm}
\resizebox{\columnwidth}{!}{
\setlength{\tabcolsep}{2.0pt}
\begin{tabular}{@{}l*{7}{c}@{}}
\toprule
Method
& \shortstack{Success\\(\%)}
& \shortstack{Collision\\(\%)}
& \shortstack{Unreached\\(\%)}
& \shortstack{Replanning\\cycles}
& \shortstack{Detour\\ratio}
& \shortstack{Time /\\cycle (ms)}
& \shortstack{Time /\\trial (s)} \\
\midrule
Prior
& 20.4 & 79.6 & 0.0 & 6.7\,$\pm$\,0.2 & 1.13\,$\pm$\,0.02 & 62.1\,$\pm$\,0.0 & 0.4\,$\pm$\,0.0 \\
GG-DP
& 63.8 & 15.6 & 20.6 & 54.8\,$\pm$\,2.6 & 1.73\,$\pm$\,0.06 & 841.0\,$\pm$\,2.4 & 46.1\,$\pm$\,2.2 \\
GRACE
& 75.8 & 19.0 & 5.2 & 33.4\,$\pm$\,1.6 & 1.88\,$\pm$\,0.07 & 267.0\,$\pm$\,0.3 & 8.9\,$\pm$\,0.4 \\
DOIT 
& 78.0 & 6.0 & 16.0 & 49.5\,$\pm$\,2.4 & 2.10\,$\pm$\,0.09 & 393.8\,$\pm$\,0.8 & 19.5\,$\pm$\,0.9 \\
\textbf{Ours} 
& \textbf{79.4} & 12.0 & 8.6 & 36.4\,$\pm$\,1.9 & 1.68\,$\pm$\,0.05 & 273.6\,$\pm$\,0.5 & 10.0\,$\pm$\,0.5 \\
\bottomrule
\end{tabular}
}
\vspace{-2mm}
\end{table}
\textbf{7-DoF Motion Planning under Unseen Obstacles.} Table~\ref{tab:3d_results_best2} shows that CleanGuide achieves the highest success rate of 79.4\% on Panda-Spheres3D. DOIT comes closest at 78.0\%, but our method uses 26\% fewer replanning cycles, achieves a 20\% lower detour ratio, and reduces time per cycle and trial by 31\% and 49\%, respectively. GRACE is slightly faster per cycle but has a 3.6 percentage-point lower success rate and a 12\% higher detour ratio. GG-DP degrades substantially on this higher-dimensional, multi-constraint task, achieving 63.8\% success while requiring over three times the computation. These results demonstrate that our approach achieves a favorable balance of task success, trajectory efficiency, and inference latency in this higher-dimensional, multi-constraint setting. Figure~\ref{fig:panda_snapshots} illustrates CleanGuide's collision-free rerouting around unseen obstacles.

\begin{table*}[t]
\centering
\setlength{\tabcolsep}{6pt}
\renewcommand{\arraystretch}{1.0}
\caption{MuJoCo deployment-time adaptation to unseen residual reward objectives
}
\label{tab:mujoco_results}
\vspace{-2mm}
\resizebox{\textwidth}{!}{
\setlength{\tabcolsep}{2.0pt}
\begin{tabular}{@{}l*{16}{c}@{}}
\toprule
& \multicolumn{4}{c}{Hopper (height)}
& \multicolumn{4}{c}{HalfCheetah (angle)}
& \multicolumn{4}{c}{Ant (y-velocity)}
& \multicolumn{4}{c}{Swimmer (angle)} \\
\cmidrule(lr){2-5}
\cmidrule(lr){6-9}
\cmidrule(lr){10-13}
\cmidrule(l){14-17}
Method
& \shortstack{Total\\return}
& \shortstack{Base\\return}
& \shortstack{Add-on\\return}
& \shortstack{Time /\\episode (s)}
& \shortstack{Total\\return}
& \shortstack{Base\\return}
& \shortstack{Add-on\\return}
& \shortstack{Time /\\episode (s)}
& \shortstack{Total\\return}
& \shortstack{Base\\return}
& \shortstack{Add-on\\return}
& \shortstack{Time /\\episode (s)}
& \shortstack{Total\\return}
& \shortstack{Base\\return}
& \shortstack{Add-on\\return}
& \shortstack{Time /\\episode (s)} \\
\midrule
Prior
& 1108.0\,$\pm$\,1.1 & 601.6\,$\pm$\,0.4 & 506.4\,$\pm$\,1.5 & 0.71\,$\pm$\,0.00
& 146.0\,$\pm$\,1.9 & 452.3\,$\pm$\,1.8 & -306.3\,$\pm$\,1.1 & 1.48\,$\pm$\,0.00
& 1094.5\,$\pm$\,6.5 & 1109.8\,$\pm$\,4.4 & -15.3\,$\pm$\,5.2 & 1.55\,$\pm$\,0.00
& -65.8\,$\pm$\,0.44 & 61.2\,$\pm$\,0.17 & -127.0\,$\pm$\,0.43 & 0.62\,$\pm$\,0.00 \\
GG-DP
& \textbf{1180.1\,$\pm$\,4.4} & 583.6\,$\pm$\,0.7 & 596.5\,$\pm$\,4.6 & 17.30\,$\pm$\,0.01
& 210.7\,$\pm$\,2.1 & 423.4\,$\pm$\,2.1 & -212.8\,$\pm$\,1.0 & 8.92\,$\pm$\,0.03
& 1133.1\,$\pm$\,11.8 & 997.0\,$\pm$\,10.7 & 136.0\,$\pm$\,5.6 & 12.11\,$\pm$\,0.00
& \textbf{5.5\,$\pm$\,0.12} & 9.8\,$\pm$\,0.13 & -4.3\,$\pm$\,0.04 & 10.65\,$\pm$\,0.01 \\
GRACE
& 1148.0\,$\pm$\,0.9 & 590.3\,$\pm$\,0.3 & 557.8\,$\pm$\,1.0 & 2.68\,$\pm$\,0.00
& 234.2\,$\pm$\,4.5 & 388.7\,$\pm$\,3.8 & -154.5\,$\pm$\,1.6 & 2.28\,$\pm$\,0.00
& 1155.0\,$\pm$\,9.1 & 1034.8\,$\pm$\,8.2 & 120.2\,$\pm$\,6.2 & 2.77\,$\pm$\,0.00
& -2.3\,$\pm$\,0.14 & 0.4\,$\pm$\,0.16 & -2.7\,$\pm$\,0.03 & 1.81\,$\pm$\,0.00 \\
DOIT
& 1165.1\,$\pm$\,0.8 & 589.1\,$\pm$\,0.3 & 576.0\,$\pm$\,1.0 & 3.60\,$\pm$\,0.00
& 246.9\,$\pm$\,4.2 & 397.0\,$\pm$\,4.8 & -150.1\,$\pm$\,1.3 & 4.59\,$\pm$\,0.02
& 1163.5\,$\pm$\,7.5 & 1054.6\,$\pm$\,6.9 & 108.9\,$\pm$\,5.0 & 3.24\,$\pm$\,0.00
& -58.8\,$\pm$\,0.44 & 58.6\,$\pm$\,0.12 & -117.4\,$\pm$\,0.40 & 0.94\,$\pm$\,0.00 \\
\textbf{Ours}
& 1176.3\,$\pm$\,0.9 & 583.0\,$\pm$\,0.5 & 593.2\,$\pm$\,1.3 & 2.67\,$\pm$\,0.00
& \textbf{331.9\,$\pm$\,3.3} & 360.2\,$\pm$\,2.6 & -28.3\,$\pm$\,0.8 & 2.23\,$\pm$\,0.00
& \textbf{1180.2\,$\pm$\,9.4} & 1071.7\,$\pm$\,7.8 & 108.5\,$\pm$\,4.9 & 2.29\,$\pm$\,0.00
& 1.5\,$\pm$\,0.11 & 5.7\,$\pm$\,0.12 & -4.2\,$\pm$\,0.02 & 1.94\,$\pm$\,0.00 \\
\bottomrule
\end{tabular}
}
\vspace{-4mm}
\end{table*}

\textbf{Residual-Reward Adaptation in MuJoCo.} Table~\ref{tab:mujoco_results} shows that our method achieves the highest total return on HalfCheetah and Ant while nearly matching GG-DP on Hopper and Swimmer, where GG-DP requires $5.5\times$--$6.5\times$ as much wall-clock time per episode. Among gradient-free methods, our method achieves the highest total return on all four tasks and the lowest average time per episode ($2.28\,\mathrm{s}$, compared with $2.39\,\mathrm{s}$ for GRACE and $3.09\,\mathrm{s}$ for DOIT). These findings demonstrate CleanGuide’s effectiveness in adapting frozen policies to new behavioral preferences encoded by deployment-time residual rewards.

\subsection{Ablation Study}
\label{sec:ablation_conditional}
\begin{table*}[t]
\centering
\setlength{\tabcolsep}{2.0pt}
\renewcommand{\arraystretch}{1.0}
\caption{Conditional clean-action approximation. Each entry reads
NarrowPassage / Panda-Spheres3D}
\label{tab:conditional_approx}
\vspace{-1.5mm}
\resizebox{1.0\textwidth}{!}{
\begin{tabular}{@{}lccr*{7}{c}@{}}
\toprule
\multicolumn{4}{c}{Conditional clean-action approximation}
& \multicolumn{7}{c}{NarrowPassage ($n_{\mathrm{eval}}{=}166$) / Panda results ($n_{\mathrm{eval}}{=}500$)} \\
\cmidrule(lr){1-4}
\cmidrule(l){5-11}
Variant
& Candidate / clean proxy \(A_{0,k}^{(i)}\)
& Cost proxy \(c_k^{(i)}\)
& \shortstack{Extra NFEs}
& \shortstack{Success (\%)}
& \shortstack{Collision (\%)}
& \shortstack{Unreached (\%)}
& \shortstack{Replanning cycles}
& \shortstack{Detour ratio}
& \shortstack{Time / cycle (ms)}
& \shortstack{Selected values} \\
\midrule

\begin{tabular}[c]{@{}l@{}}
Full\\
denoising
\end{tabular}
&
\(\begin{gathered}
B_{k-1}^{(i)}\sim p_\theta(\cdot\mid B_k,o_t),\\
A_{0,k}^{(i)}
=\textsc{DenoiseToZero}(B_{k-1}^{(i)},k-1)
\end{gathered}\)
&
\(J(A_{0,k}^{(i)};o_t)\)
&
\(N(k-1)\)
& 60 / 75.4
& 31 / 20.4
& 9 / 4.2
& 13.9\,$\pm$\,0.9 / 29.5\,$\pm$\,1.5
& 2.01\,$\pm$\,0.12 / 1.68\,$\pm$\,0.07
& 367.9\,$\pm$\,0.2 / 646.9\,$\pm$\,1.8
&
\(\begin{gathered}
\eta{=}0.75,\lambda{=}0.01\\
\eta{=}1,\lambda{=}0.01
\end{gathered}\)
\\

\cmidrule(lr){1-11}

\begin{tabular}[c]{@{}l@{}}
Fixed clean\\
Gaussian
\end{tabular}
&
\(A_{0,k}^{(i)}
\sim\mathcal N(\widehat A^\theta_{0,k},\sigma^2I)\)
&
\(J(A_{0,k}^{(i)};o_t)\)
&
0
& 83 / 57.4
& 17 / 30.2
& \textbf{0} / 12.4
& \textbf{11.2}\,$\pm$\,0.5 / 36.1\,$\pm$\,2.2
& \textbf{1.66}\,$\pm$\,0.05 / \textbf{1.39}\,$\pm$\,0.03
& \textbf{66.0}\,$\pm$\,0.1 / \textbf{267.1}\,$\pm$\,0.3
&
\(\begin{gathered}
\sigma{=}0.25,\lambda{=}0.3\\
\sigma{=}0.125,\lambda{=}0.1
\end{gathered}\)
\\

\cmidrule(lr){1-11}

\begin{tabular}[c]{@{}l@{}}
One-step proxy\\
(DOIT-inspired)
\end{tabular}
&
\(\begin{gathered}
B_{k-1}^{(i)}\sim p_\theta(\cdot\mid B_k,o_t),\\
A_{0,k}^{(i)}
=\textsc{OneStepClean}
(B_{k-1}^{(i)},B_k,\widehat A^\theta_{0,k})
\end{gathered}\)
&
\(J(A_{0,k}^{(i)};o_t)\)
&
0
& 80 / 77.4
& 19 / 14.2
& 1 / 8.4
& 12.2\,$\pm$\,0.7 / 37.4\,$\pm$\,1.9
& 1.75\,$\pm$\,0.07 / 1.77\,$\pm$\,0.07
& 70.7\,$\pm$\,0.1 / \textbf{267.1}\,$\pm$\,0.4
&
\(\begin{gathered}
\eta{=}0.75,\lambda{=}0.1\\
\eta{=}0.75,\lambda{=}0.01
\end{gathered}\)
\\

\cmidrule(lr){1-11}

\begin{tabular}[c]{@{}l@{}}
Reverse-state proxy\\
(GRACE-inspired)
\end{tabular}
&
\(\begin{gathered}
B_{k-1}^{(i)} \sim
\mathcal{N}\!\left(
\mathbb{E}[B_{k-1}\mid B_k,o_t],\Sigma_{g,k}
\right),\\
A_{0,k}^{(i)}
=D_\theta(B_{k-1}^{(i)},o_t,k-1)
\end{gathered}\)
&
\(J(B_{k-1}^{(i)};o_t)\)
&
\(N\)
& 43 / 51.2
& 12 / 48.8
& 45 / \textbf{0.0}
& 29.1\,$\pm$\,1.0 / \textbf{22.7}\,$\pm$\,0.7
& 3.26\,$\pm$\,0.22 / 1.95\,$\pm$\,0.07
& 106.7\,$\pm$\,0.1 / 304.0\,$\pm$\,0.1
&
\(\begin{gathered}
\sigma_g{=}4,\lambda{=}0.3\\
\sigma_g{=}2,\lambda{=}0.03
\end{gathered}\)
\\

\cmidrule(lr){1-11}

\textbf{Ours}
&
\(A_{0,k}^{(i)}
\sim\mathcal N\!\left(
\widehat A^\theta_{0,k},
\gamma^2(1-\bar\alpha_k)I
\right)\)
&
\(J(A_{0,k}^{(i)};o_t)\)
&
0
& \textbf{89} / \textbf{79.4}
& \textbf{8} / \textbf{12.0}
& 3 / 8.6
& 13.4\,$\pm$\,0.7 / 36.4\,$\pm$\,1.9
& 1.78\,$\pm$\,0.07 / 1.68\,$\pm$\,0.05
& 69.1\,$\pm$\,0.1 / 273.6\,$\pm$\,0.5
&
\(\begin{gathered}
\gamma{=}1,\lambda{=}0.3\\
\gamma{=}0.75,\lambda{=}0.1
\end{gathered}\)
\\

\bottomrule
\end{tabular}
}
\vspace{-4mm}
\end{table*}

\textbf{Conditional Clean-Action Approximation.}
We compare our schedule-aware local Gaussian against four alternatives differing in candidate construction and cost evaluation. All variants use the same frozen policy, evaluation budget, cost-weighted clean-action guidance update, and are evaluated by success rate, detour ratio, and inference latency on NarrowPassage and Panda-Spheres3D. Full denoising samples reverse-state candidates and completes each through the remaining reverse process. The fixed clean Gaussian samples directly in clean space with a step-independent variance. The DOIT-inspired variant samples one-step reverse-state candidates and maps them to clean-action surrogates for cost evaluation. The GRACE-inspired variant evaluates one-step reverse-state candidates directly, maps them individually to clean-action predictions, and takes their cost-weighted mean as the guidance target.

Our schedule-aware proposal achieves the highest success rate on both NarrowPassage and Panda-Spheres3D (Table~\ref{tab:conditional_approx}). Although full denoising better matches the nominal clean-action conditional, a finite candidate set may insufficiently cover low-cost actions under deployment shifts. Our local proposal instead explores around the current denoiser prediction at each guided step, adapting its spread to the noise level for more effective coverage under the same inference budget. The fixed clean Gaussian and one-step clean proxy provide the closest performance, as both evaluate costs and construct guidance in clean-action space. Their remaining gap to ours supports adapting candidate spread to denoising uncertainty for more stable exploration than a fixed scale or one-step proxy. In contrast, the substantially weaker reverse-state proxy highlights the importance of evaluating deployment costs in executable clean-action space rather than on intermediate reverse states.

\section{CONCLUSION}

We presented CleanGuide, a clean-action-aligned guidance method for training-free deployment-time adaptation of frozen diffusion policies. CleanGuide derives the exact denoising target as the deployment-cost-weighted conditional mean of clean action chunks compatible with the current noisy state and approximates it using a schedule-aware local Gaussian proposal, enabling guidance without additional diffusion-network calls for candidate generation. Across unseen-obstacle navigation, 7-DoF motion planning, and MuJoCo residual-reward adaptation, CleanGuide achieves the highest or tied-highest task performance among evaluated gradient-free methods on every task, together with the lowest detour ratios in motion planning and inference latency comparable to the fastest baselines.

Our deployment cost covers only the predicted chunk rollout,
leaving consequences beyond that horizon unoptimized. In addition, the local Gaussian approximation may provide limited coverage when low-cost behaviors are distant or multimodal. Future work could address these limitations through longer-horizon objectives and more expressive clean-action proposals.

\appendix

\section{Additional Experimental Details}
\label{app:experimental_details}
\textbf{Deployment costs.}
Let \([z]_+:=\max(0,z)\) and
\(v(q):=\mathbf{1}_{\mathrm{coll}}(q)+\mathbf{1}_{\mathrm{lim}}(q)\).
The deployment costs are
\begin{equation}
\begin{aligned}
J_{\mathrm{2D}}
&=\sum_{h=1}^{H}\left[
\mathbf{1}_{\mathrm{coll}}(x_h)
+\left(\frac{[0.05-c(x_h)]_+}{0.05}\right)^2
\right],\\
J_{\mathrm{Panda}}
&=\sum_{h=1}^{H}\left[
v(q_h)
+\left(\frac{s(q_h)}{0.087}\right)^2
+\left(\frac{\ell(q_h)}{0.05}\right)^2
\right].
\end{aligned}
\label{eq:deployment_costs}
\end{equation}
Here, \(c\) denotes obstacle clearance; \(\mathbf{1}_{\mathrm{coll}}\) covers obstacle, self-collision, and workspace-boundary violations; \(\mathbf{1}_{\mathrm{lim}}\) covers joint-limit violations; and \(s\) and \(\ell\) denote the smooth clearance penalty and
joint-limit excess, respectively.

\textbf{Sampling and control settings.}
Motion planning uses action chunks of length \(H=16\), executes \(H_{\mathrm{exec}}=8\) actions per replanning cycle, and uses 15-step DDIM (\(K=15,\eta=0.5\)) in the main comparisons. Gradient-free methods use \(N=64\) deployment-cost evaluations per guided step, and ours guides all steps unless otherwise noted. MuJoCo uses \(H_{\mathrm{exec}}=1\) and \(K=10\), with residual rewards evaluated over the full predicted chunk.

\textbf{Hyperparameter selection.}
Table~\ref{tab:hyperparameters} reports the search grids and selected values for motion planning and MuJoCo. \(S\), \(NP\), \(U\), and \(P\) denote Simple2D, NarrowPassage, U-trap, and Panda, respectively; \(H\), \(HC\), \(A\), and \(Sw\) denote Hopper, HalfCheetah, Ant, and Swimmer, respectively.

\begin{table}[t]
\centering
\scriptsize
\caption{Hyperparameter search grids and selected values.}
\vspace{-2mm}
\label{tab:hyperparameters}

\resizebox{0.70\columnwidth}{!}{%
\begin{minipage}{\columnwidth}
\centering
\scriptsize

\textbf{Motion planning}\par\smallskip
{
\setlength{\tabcolsep}{2.5pt}
\renewcommand{\arraystretch}{1.15}
\begin{tabular}{
    @{}
    p{0.10\columnwidth}
    p{0.34\columnwidth}
    p{0.46\columnwidth}
    @{}
}
\toprule
Method & Search grid & Selected values \\
\midrule
GG-DP
&
\(\rho\in\{0.05,\ldots,6.3\}\)
\newline
\(\eta_{\mathrm{GG}}\in\{0.03,\ldots,300\}\)
&
\(S:(0.23,1.0)\), \(NP:(0.15,0.33)\)
\newline
\(U:(2.1,10)\), \(P:(0.15,0.3)\)
\\
GRACE
&
\(\sigma_g\in\{1,2,4,8\}\)
\newline
\(\lambda\in\{0.03,0.1,0.3,1\}\)
&
\(S:(2,0.1)\), \(NP:(2,0.1)\)
\newline
\(U:(8,0.1)\), \(P:(4,0.3)\)
\\
DOIT
&
\(L\in\{6,10,12,15\}\)
\newline
\(\lambda\in\{0.03,0.1,0.3,1\}\)
&
\(S:(15,1)\), \(NP:(12,0.3)\)
\newline
\(U:(15,0.1)\), \(P:(15,0.3)\)
\\
Ours
&
\(\gamma\in\{0.5,0.75,1,2\}\)
\newline
\(\lambda\in\{0.03,0.1,0.3\}\)
&
\(S:(1,0.3)\), \(NP:(1,0.3)\)
\newline
\(U:(2,0.3)\), \(P:(0.75,0.1)\)
\\
\bottomrule
\end{tabular}
}

\medskip
\textbf{MuJoCo}\par\smallskip
{
\setlength{\tabcolsep}{2.5pt}
\renewcommand{\arraystretch}{1.15}
\begin{tabular}{
    @{}
    p{0.10\columnwidth}
    p{0.34\columnwidth}
    p{0.46\columnwidth}
    @{}
}
\toprule
Method & Search grid & Selected values \\
\midrule
GG-DP
&
\(\rho\in\{0.01,\ldots,3\}\)
\newline
\(\eta_{\mathrm{GG}}\in\{0.01,\ldots,30\}\)
&
\(H:(0.3,0.3)\), \(HC:(0.05,0.1)\)
\newline
\(A:(0.05,3)\), \(Sw:(0.7,1)\)
\\
GRACE
&
\(\sigma_g\in\{0.25,\ldots,64\}\)
\newline
\(\lambda\in\{0.01,\ldots,3\}\)
&
\(H:(4,1)\), \(HC:(32,3)\)
\newline
\(A:(1,0.3)\), \(Sw:(32,0.1)\)
\\
DOIT
&
\(L\in\{1,\ldots,10\}\)
\newline
\(\lambda\in\{0.03,\ldots,3\}\)
&
\(H:(10,1)\), \(HC:(8,1)\)
\newline
\(A:(4,1)\), \(Sw:(2,0.3)\)
\\
Ours
&
\(\gamma\in\{0.01,\ldots,8\}\)
\newline
\(\lambda\in\{0.01,\ldots,1\}\)
&
\(H:(0.5,0.01)\), \(HC:(4,0.3)\)
\newline
\(A:(0.5,0.3)\), \(Sw:(8,0.3)\)
\\
\bottomrule
\end{tabular}
}

\par\vspace{2pt}
\noindent\parbox{\columnwidth}{\raggedright\scriptsize
On Ant, the guided-step window \(L\in\{3,\ldots,10\}\) was also tuned for GG-DP, GRACE and Ours; Ours selected \(L{=}5\), and GG-DP and GRACE selected \(L{=}10\).}
\vspace{-2mm}
\end{minipage}%
}
\end{table}

\textbf{Evaluation protocol.}
For each 2D environment, held-out trials are split equally into disjoint validation and report sets; we use 60 validation trials for Panda and 20 validation episodes per MuJoCo task. All splits follow the same held-out deployment distribution. Replanning budgets are 40 and 160 cycles for 2D and Panda, with goal tolerances of \(0.05\) and \(0.03\), respectively. All methods use a common sampler seed for each report instance. Runtime is measured on an NVIDIA RTX PRO 6000 Blackwell.

\section*{ACKNOWLEDGMENT}
OpenAI ChatGPT and Anthropic Claude were used for experimental code generation (Sec.~V) and language editing throughout the manuscript. The authors take full responsibility for the content of this paper.

\bibliographystyle{IEEEtran}
\bibliography{references}

\end{document}